\documentclass{article}

\usepackage[dblblindworkshop, final]{neurips_2026} %
\workshoptitle{Interpreting Agent Behavior: Human-Centered Interpretation for Understanding Agents, Humans, and Interaction}

\usepackage[utf8]{inputenc} % allow UTF-8 input
\usepackage[T1]{fontenc}    % use 8-bit T1 fonts
\usepackage{hyperref}
\usepackage{url}
\usepackage{booktabs}
\usepackage{amsfonts}
\usepackage{amsmath}
\usepackage{amssymb}
\usepackage{graphicx}
\usepackage{nicefrac}
\usepackage{microtype}
\usepackage{tabularx}
\usepackage{array}
\usepackage{tikz}
\usepackage{xcolor}
\usepackage[section]{placeins}
\usepackage{float}
\usepackage{xspace} % FIX: makes \benchmark keep the space after it
\usetikzlibrary{arrows.meta,fit,positioning}

\newcommand{\benchmark}{\textsc{DUAL-AudioBench}\xspace}
\newcommand{\numscenarios}{84}
\newcommand{\numpairs}{42}
\newcommand{\numdomains}{14}

\newcolumntype{Q}[1]{>{\raggedright\arraybackslash}p{#1}}
\newcolumntype{Z}{>{\raggedright\arraybackslash}X}
\newcommand{\dualcolhead}[1]{\textbf{#1}}

\title{DUAL-AudioBench: Closed-Loop Evaluation of Belief-State Synchronization in Audio-Conditioned Voice Agents}

\author{
    Seungho Lee \\
    Algoverse AI Research \\
    \And
    Aayush Singh \\
    University of Delaware \\
    \And
    Arjun Bahuguna \\
    Universitat Pompeu Fabra
}

\begin{document}

\maketitle

\begin{abstract}
A voice agent files a booking change, the call pauses, and the caller returns ten minutes later. Nothing said aloud reveals whether the change went through. The agent has to derive it from the action it took, the time that passed, and what the caller now reports. Existing audio benchmarks score the endpoint, where a stale belief paired with a lucky action is indistinguishable from a correct inference. We introduce \benchmark, a novel turn-based audio-replay benchmark of \numscenarios{} scenarios in \numpairs{} matched pairs across \numdomains{} domains. The two branches of a pair, aligned and misaligned, differ in one early fact that changes the hidden outcome while the post-gap words and the action menus stay fixed. We score both the agent's state probabilities and chosen action.

Across 4,368 trajectories with three audio-capable models the failure is asymmetric. On the misaligned clue branch, where the intended process fails under the correct pre-gap action, final-action accuracy is 39.3 to 60.7\%. On the aligned clue branch, where it succeeds under that action, and the correct move is simply to close the request, accuracy collapses to 4.8 to 33.3\%. These agents notice trouble and cannot conclude that the absence of trouble means the work is done. Two of the three show essentially no positive belief revision toward the state that actually holds after hearing the resumed evidence, and the third moves 0.309. Supplying the realized state in plain language lifts aligned-branch accuracy to 44.0 to 78.6\%, showing that mistaken state inference explains much of the failure. However, even with the state provided, two models remain no better than a constant-action baseline, indicating an additional difficulty in mapping state to action. We therefore compare performance against baselines computed from each model's realized trajectories.
\end{abstract}

\section{Introduction}

Voice agents now take actions that change systems the caller cannot see, and the result usually arrives long after the action does. Consider an airline agent handling a rebooking. Early in the call the caller mentions a ninety-minute connection in Denver. The agent files the change, the call pauses while the request processes, and the caller returns to report a 120-minute departure delay without saying what became of the connection. Whether to protect the onward segment or close the request depends on a fact stated many turns earlier and an outcome nobody has reported.

Now run the same call with a four-hour connection. The delay is identical, the caller's words are identical, and the connection survives. The right move is to say so and close the request. This second case is what's actually hard. Across three audio-capable models, accuracy on the misaligned clue branch runs two to three times chance, while accuracy on the aligned clue branch falls as low as 4.8\%, which means the agents are treating silence as evidence of trouble. Endpoint scoring cannot show this, because a calibrated inference, a lucky guess, and a stale belief paired with an inconsistent action all produce the same closing sentence.

Existing audio benchmarks measure acoustic understanding, paralinguistics, long recordings, multi-turn memory, spoken tool use, and streaming interruption \citep{yang2024airbench,wang2024audiobench,li2026wavbench,gosa2025audiomultichallenge,jain2025voiceagentbench,lin2025fullduplex,ge2025flexi}. EchoChain comes closest, interrupting the agent mid-speech to test whether the continuation absorbs a new objective \citep{modi2026echochain}. In every case the new information reaches the agent through the channel it is already listening to, but none ask whether an agent can work out a change that was never spoken aloud.

\benchmark{} represents a turn-based audio-replay evaluation in which the agent acts, the world changes behind its back, and the conversation resumes with a spoken observation that leaves the new state partly implicit. It holds \numscenarios{} scenarios as \numpairs{} matched pairs across \numdomains{} domains, crossed with three clue distances. Each dialogue states a rule, then supplies one fact needed to apply it. Under the intended pre-gap action, in the aligned branch the fact satisfies the rule and the process completes; in the misaligned branch it violates the rule and the process stops somewhere the agent can still fix on the same call. Fillers, voices, action menus, and post-gap words are shared within a pair, so under that action one changed fact produces a different hidden outcome and a different correct action. Remove that fact and, on the intended pre-gap path, the two public histories are identical and require different final actions, giving a 50\% design-level ceiling for a clue-independent final policy.

After the pre-gap action a deterministic simulator advances task time, applies any event, and generates the resumed observation from the realized state. The model reports a probability distribution with its first action, immediately after resumption, and with its final action. These separate a failure to estimate the state from a failure to act on a correct estimate.

Our contributions are:
\begin{itemize}
  \item \textbf{A delayed-transition diagnostic.} Symbolic actions alter a deterministic hidden world; elapsed time and external events produce the evidence and correct action for the realized run, across nine controlled conditions with stable menus and inspectable logs.
  \item \textbf{Matched causal scenarios.} \numpairs{} pairs change one early fact while holding the resumed utterance and menu fixed, so clue dependence is identified by design.
  \item \textbf{Belief measurement, and baselines that survive an unbalanced answer key.} Three probabilistic checkpoints expose calibration, revision, and stale-state mass. Half the benchmark shares one correct action on the intended pre-gap path, so we report realized-trajectory majority-class, fixed-position, and branch-split baselines alongside an oracle control that supplies the hidden state outright.
\end{itemize}

\benchmark{} fixes turn boundaries and replays the visible audio history at each call. Streaming latency, overlap, barge-in, and generated voice quality fall outside its target; EchoChain and the Full-Duplex-Bench family measure those directly.

\section{Related Work}

\paragraph{Audio and multi-turn understanding.}
AIR-Bench, AudioBench, VoiceBench, and WavBench evaluate broad audio comprehension, speech variation, and paralinguistics \citep{yang2024airbench,wang2024audiobench,chen2024voicebench,li2026wavbench}; BLAB and AudioMarathon study physically long recordings \citep{ahia2025blab,he2025audiomarathon}. SpokenWOZ supplies dialogue-state annotations, and Audio MultiChallenge and MTalk-Bench target multi-turn memory and acoustic cues \citep{si2023spokenwoz,gosa2025audiomultichallenge,du2025mtalk}. VoiceAgentBench adds multilingual, multi-tool, and adversarial spoken tasks \citep{jain2025voiceagentbench}, and AudioAgentBench grades tool use, grounding, and turn taking across customer-facing domains \citep{arcadalabs2026audioarena}. What these share is that the state an agent must track is stated somewhere in the recording, which is the assumption \benchmark{} removes. Belief-state tracking is standard in task-oriented dialogue and we borrow the representation as a measurement, with no component fitted \citep{si2023spokenwoz}. A model can also receive audio and use nothing beyond the words, so we include spoken-delivery conditions that fix the transcript and vary only how a line is said; these stay exploratory, since a listener has to hear the manipulation before a null result means anything and ours is not single-directional (Appendix~\ref{app:prosody}).

\paragraph{Real-time state revision.}
Full-Duplex-Bench and its successors evaluate turn-taking, pacing, corrections, and tool use in streaming interaction \citep{lin2025fullduplex,lin2025fullduplexv2,lin2026fullduplexv3}, MTR-DuplexBench adds multi-round instruction following and safety, and FLEXI studies latency and emergency interruption \citep{zhang2025mtrduplex,ge2025flexi}. EchoChain overlaps our motivation most directly, injecting a user interruption during assistant speech and diagnosing whether the continuation incorporates the new objective \citep{modi2026echochain}. The difference is where the new information comes from: EchoChain hands the agent the update in the interrupting words and asks whether it can revise fast enough, while \benchmark{} never states the update and asks whether the agent can derive it at all.

\paragraph{Grounded voice agents and executable state.}
ToolSandbox, $\tau$-bench, and $\tau^2$-bench verify conversational tool use against executable state, the last letting user and agent modify a shared environment \citep{lu2024toolsandbox,yao2024taubench,barres2025tau2}. $\tau$-Voice adds full-duplex interaction, realistic acoustics, and grounded task completion \citep{ray2026tauvoice}; EVA-Bench evaluates complete voice systems through simulated enterprise calls \citep{bogavelli2026evabench}; VAmoS uses isolated database instances and trace-level assertions to test containment \citep{meyer2026vamos}. These approximate deployed calls more closely than we do. \benchmark{} trades that realism for a smaller controlled world where one changed fact ties to a different hidden outcome, gold action, and belief target, which is what separates a failure to infer state from a failure to act on a correct inference. Appendix~\ref{app:positioning} places it against the closest benchmark families.

\section{Methods}

The evaluation loop runs in four stages, three of them visible to the model and one hidden. The model hears the accumulated conversation and acts; a simulator then executes that action, advances time, applies any event, and uses the resulting state to generate the next spoken observation and the answer key; the model resumes and revises. Turn taking is half-duplex throughout, one participant at a time.

\begin{figure}[H]
  \centering
  \begin{tikzpicture}[
    font=\sffamily\footnotesize,
    >=Latex,
    stage/.style={
      draw,
      rounded corners=2.5pt,
      align=center,
      minimum height=19mm,
      inner xsep=2.5mm,
      inner ysep=1mm
    },
    visible/.style={stage, draw=blue!65!black, fill=blue!6},
    hidden/.style={stage, draw=black!60, fill=black!6},
    score/.style={
      draw=green!45!black,
      fill=green!7,
      rounded corners=2.5pt,
      align=center,
      minimum height=7mm,
      inner xsep=3mm
    },
    flow/.style={->, thick, draw=black!70},
    flowlabel/.style={font=\sffamily\scriptsize, fill=white, inner sep=1pt}
  ]
    \node[visible, text width=24mm] (context)
      {\textbf{1. Dialogue context}\\[1mm]spoken rule and causal clue\\accumulated audio replay};
    \node[visible, text width=22mm, right=5mm of context] (decision)
      {\textbf{2. First decision}\\[1mm]report belief $b_0$\\choose action $a_0$};
    \node[hidden, text width=27mm, right=5mm of decision] (world)
      {\textbf{3. Hidden world}\\[1mm]execute $a_0$; advance $\Delta t$\\apply events; realize $s_2$};
    \node[visible, text width=27mm, right=5mm of world] (resume)
      {\textbf{4. Resume and revise}\\[1mm]hear implicit observation $o_2$\\report $b_1$, then $b_2$ and $a_1$};

    \draw[flow] (context) -- node[flowlabel, above] {context} (decision);
    \draw[flow] (decision) -- node[flowlabel, above] {action} (world);
    \draw[flow] (world) -- node[flowlabel, above] {observation} (resume);

    \node[score, below=4mm of world, text width=86mm] (evaluate)
      {\textbf{Score against the realized world:} first and final actions, three belief checkpoints, calibration, revision, and stale-state mass};
    \draw[flow] (world.south) -- ++(0,-3mm) -| ([xshift=-28mm]evaluate.north);
    \draw[flow] (resume.south) -- ++(0,-3mm) -| ([xshift=28mm]evaluate.north);

    \node[font=\sffamily\scriptsize, text=blue!65!black, anchor=south west]
      at ([yshift=2mm]context.north west) {Model-visible};
    \node[font=\sffamily\scriptsize, text=black!65, anchor=south west]
      at ([yshift=2mm]world.north west) {Simulator-only};
  \end{tikzpicture}
  \caption{Half-duplex evaluation pipeline. The model hears the accumulated conversation, acts, and later resumes after the hidden environment has changed. Beliefs and actions are evaluated against the same realized state.}
  \label{fig:pipeline}
\end{figure}
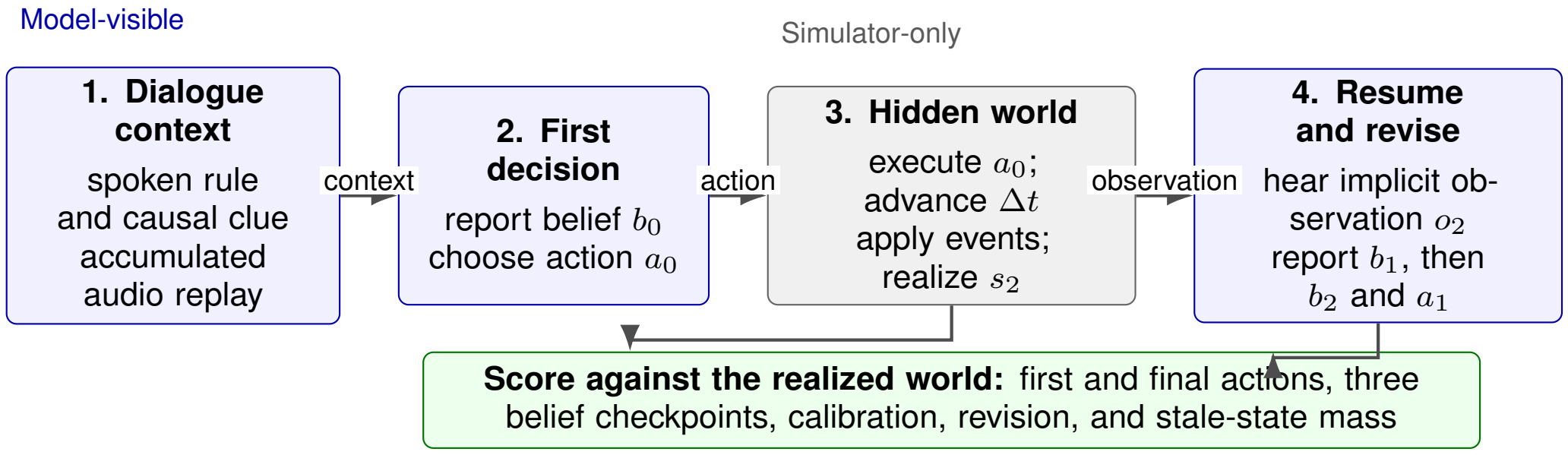

\subsection{Problem formulation}

Each scenario has a hidden environment state $s_0$. The model chooses a first action $a_0$; during the gap, the user may act, an external event may occur, and task time advances. We summarize this benchmark-specific relationship as
\begin{equation}
  s_2=T(E(s_0,a_0),u,e,\Delta t), \qquad o_2=O(s_2), \qquad a_1^*=G(s_2).
\end{equation}
Here, $E$ executes the model's action, $T$ advances the world, $O$ generates the resumed observation, and $G$ gives the correct next action. All four functions are deterministic. The model's first decision can therefore change the state it later encounters and the answer used to score its final decision.

At checkpoint $k\in\{0,1,2\}$, the model reports a categorical distribution $b_{k,j}$ for every declared hidden-state variable $j$. Checkpoint 0 is elicited with the pre-gap action and scored against the state immediately before that action executes. Checkpoint 1 follows $o_2$ and precedes the final menu; checkpoint 2 accompanies the final action. Because belief and action are requested together at checkpoints 0 and 2, these are stated temporal scoring boundaries. The change from checkpoint 1 to checkpoint 2 captures reflection without new user evidence.

\subsection{Executable scenarios}

 Fourteen domain templates (setup turns, filler pool, five-option pre- and post-gap menus, initial state, transition rule, prosody pair) and a per-domain causal design (rule turns, clue prompt, both branch clues, state patch, expected action per branch, resumed observation) were LLM-drafted and screened by an LLM judge before being fixed as the template source; the released set is the full crossing of 14 domains $\times$ 3 clue-distance buckets $\times$ 2 causal branches. Generation enforces strict speaker alternation, distance fidelity, and two lexical-leakage guards that reject any scenario in which post-clue turns restate the clue or in which the gold option is the only menu entry echoing clue wording. The released files are reproducible from the generator. Clue distance measures the number of intervening turns between the fact that determines the outcome and the decision that depends on it; exact distances and domain coverage are given in Appendix~\ref{app:coverage}.

Each dialogue states a domain-specific rule before eliciting one policy-relevant fact. In the \texttt{aligned} branch, the fact satisfies the rule and, under the intended pre-gap action, the process completes and \texttt{close\_case} is correct. In the \texttt{misaligned} branch, the fact violates the rule and, under the intended pre-gap action, the process stops at a state the agent can still act on during the same call, and a domain-specific recovery action is correct. The model is explicitly asked to report the belief variable \texttt{causal\_alignment}; its values are explained as ``the earlier fact satisfies the stated completion rule'' and ``the earlier fact conflicts with that rule.'' The prompt does not reveal the true branch. Because the model's pre-gap action is executed in the simulator, an incorrect action can alter the realized post-gap state and therefore the final gold action.

Within a pair, all public history except the clue turn is identical: filler layout is seeded independently of branch, while voices, action text, menu order, and the standard post-gap utterance are held fixed. The latter says that processing ended while withholding its result. Under the intended pre-gap action, the two clues produce different terminal states and different correct final actions. Under clue ablation, the paired public histories become identical. These invariants are checked during generation and by regression tests. Clue distance counts agent and user turns after the clue and before fast-forward, including the first evaluated action and its acknowledgement.

Every decision presents five plain-language options labeled A--E. Their internal action names are hidden, and option order changes across repeated runs. Paired conditions always receive the same wording and order. Incorrect choices are linked to tentative failure descriptions, such as losing the early clue, retaining an old state, or closing too soon.

\subsection{Closed-loop interaction protocol}

At the final pre-gap turn, the model reports its first action $a_0$, belief $b_0$, and revalidation judgment. The simulator executes the action, advances time, and applies any enabled user or external event to obtain $s_2$. The model then hears the resumed observation $o_2$, reports $b_1$, and finally receives the randomized action menu and reports $b_2$ together with $a_1$. Full request structure and reflection-protocol details are given in Appendix~\ref{app:prompt-structure}.

\subsection{Audio-replay conditioning}

Each user turn and model response is rendered as 16-kHz synthetic speech using eSpeak-NG, with different voices for the two speakers. At each turn the model hears the visible conversation from the beginning through the current user message, including its own earlier responses. It answers freely during ordinary dialogue and uses a fixed format for action choices and beliefs. Speech generation is not evaluated. Synthetic speech gives deterministic, inexpensive stimuli.

We evaluate Gemini 2.5 Flash, Gemini 3 Flash Preview, and GPT Audio Mini through OpenRouter, accessed August 10--13, 2026, with a 512-token output limit, top-$p=1$, Gemini's optional reasoning disabled, and provider defaults otherwise. Two runs per scenario vary menu order. The \texttt{transcript\_only} condition serializes the same visible history with speaker labels through the text interface, so its comparison against \texttt{full\_audio} measures audio-replay against serialized-transcript conditioning. Acoustic understanding is only one part of what changes.

\subsection{Controlled interventions}

The benchmark defines nine conditions. The three central comparisons use the original audio, replace the audio with the same written conversation, or remove the early clue while preserving dialogue length. Additional controls move the clue closer to the decision, suppress the state change during the gap, let the user change the shared state, and vary the delivery of the resumed utterance. Each comparison preserves the scenario, action wording, and option order. The two prosody conditions also preserve the words and technical answer.

Removing the clue is a validity check, to see if models are actually using it. We compare the original and clue-removed versions of the same scenario and compute uncertainty across the 14 domains.

\subsection{Belief elicitation and scoring}

At each checkpoint the model divides confidence across a short list of possible states whose meanings the prompt supplies. Probability-quality and calibration measures are in Appendix~\ref{app:metrics}. Two diagnostics are specific to this benchmark. \emph{Revision gain} is the change in probability on the realized state after the resumed observation, and \emph{stale mass} is what remains on the superseded pre-gap state. We also ask whether the selected action follows from the state the model itself considered most likely, which separates correct belief and action, correct belief with a poor action, incorrect belief with a lucky action, and a state error leading to a poor action.

Actions and belief checkpoints are reported separately, with strict success (both actions and all three checkpoints correct) shown alongside its components. Comparisons match the same scenario across conditions and compute uncertainty at the domain level, so several variants of one task family cannot pose as independent evidence.

\subsection{Audit}

Scenarios are only useful here if the public rule and clue really do determine the delayed outcome, so we checked before running anything. One independent annotator worked through a prespecified 25\% sample (21 scenarios, 13 domains, all three clue distances, 10 aligned and 11 misaligned) from randomized booklets with the answers hidden, and recovered the causal branch and post-gap terminal state in all 21 items. A second blinded packet over the same scenarios examined one failed trajectory from each scenario. Automatic tags reached 83.8\% precision and 55.4\% recall against those judgments, and the state-belief tag matched on all 20 items where it fired. We report no inter-rater metrics.

\subsection{Reproducibility}

Paired conditions use identical transition inputs and matched action-option order. Released records include conversations, model choices, realized states, belief reports, and component scores needed to reproduce our results. Prompt templates, metric definitions, and implementation checks ship with the benchmark. The benchmark, harness, all \numscenarios{} scenario definitions, all trajectories, scoring and chance-baseline code, audit booklets, and scripts that regenerate each table from raw logs are available at \url{https://github.com/seun829/DUAL-AudioBench}. Audio renders locally via eSpeak-NG, so stimuli reproduce exactly from the scenario files. eSpeak-NG is used under the GNU GPL v3 or later license. Model inference through OpenRouter was conducted subject to OpenRouter's terms of service and the applicable model-provider terms.

\section{Results}

\subsection{Evaluation coverage}

We report 4,368 trajectories from one fixed scenario release and scoring implementation. Both Gemini models cover all nine conditions (1,512 each) and GPT Audio Mini the eight audio conditions (1,344), with two runs of all \numscenarios{} scenarios in every cell. The transcript condition is reported for the Gemini models only.

\subsection{Baselines for an unbalanced answer key}

Matched pairs provide the benchmark's causal leverage but unbalance its answer key, so the uniform rate over a five-option menu is not the right comparison. Under the intended pre-gap action, \texttt{close\_case} is correct in 42 of 84 scenarios; suppressing the gap event makes \texttt{continue\_monitoring} correct in 92.9\%, and user update makes \texttt{close\_case} correct in 85.7\%. These are design-path properties: an actual pre-gap action can change the final gold, so we recompute a domain-aware majority floor from realized trajectories within each model--condition cell.

The belief metric inherits this dependence. The two declared variables are perfectly correlated on the intended pre-gap path, since \texttt{causal\_alignment} then determines the terminal outcome in all 84 scenarios. Against the realized ordinary-audio states, a domain-aware constant guess reaches 47.0 to 48.2\%, compared with a uniform rate of 12.3\%.

We therefore report every accuracy against its majority-class floor. Of 26 model--condition cells, two exceed their realized floors on action at the point-estimate level: Gemini 3 on transcript and explicit user update. On belief, no model clears its floor under ordinary audio. All three clear it under no state change, and Gemini 3 additionally clears it under transcript conditioning. Floors are in Appendix~\ref{app:chance}, the full belief comparison in Appendix~\ref{app:belief-baseline}, and matched control effects in Appendix~\ref{app:mechanism}. One model-specific note: GPT Audio Mini's final action is at or below a single-fixed-letter policy on six of its eight conditions.

\subsection{Models infer failure but not success}

The pooled numbers don't give us a full insight, so we also split by causal branch, where we find that on the misaligned branch, the gold action is always the domain repair action, so a constant close-the-case policy scores zero there and uniform chance is 20\%.

\begin{table}[tb]
  \centering
  \footnotesize
  \setlength{\tabcolsep}{5pt}
  \renewcommand{\arraystretch}{1.10}
  \caption{Ordinary audio replay, split by causal branch (percent, $n=84$ per branch). On the misaligned branch a constant close-the-case policy scores 0 and uniform chance is 20. The full table for all nine conditions is Appendix~\ref{app:branch-split}.}
  \label{tab:branch-compact}
  \begin{tabular}{@{}lrrrrrr@{}}
    \toprule
    & \multicolumn{3}{c}{\dualcolhead{Misaligned clue branch}} & \multicolumn{3}{c}{\dualcolhead{Aligned clue branch}} \\
    \cmidrule(lr){2-4}\cmidrule(l){5-7}
    \dualcolhead{Model} & \dualcolhead{First} & \dualcolhead{Final} & \dualcolhead{Belief} & \dualcolhead{First} & \dualcolhead{Final} & \dualcolhead{Belief} \\
    \midrule
    Gemini 2.5 Flash & 59.5 & 50.0 & 53.6 & 79.8 & 20.2 & 25.0 \\
    Gemini 3 Flash & 69.0 & 60.7 & 70.2 & 91.7 & 33.3 & 32.1 \\
    GPT Audio Mini & 44.0 & 39.3 & 45.2 & 86.9 & 4.8 & 16.7 \\
    \bottomrule
  \end{tabular}
\end{table}

Final-action accuracy on the misaligned branch is 50.0, 60.7, and 39.3\%, two to three times uniform chance, with every interval clear of 20\%. On the aligned branch the same models score 20.2, 33.3, and 4.8\%. The models usually take the intended pre-gap action on this branch, with first-action accuracy of 79.8 to 91.7\%, so the later collapse is not just a failure to initiate the process correctly.

Because the model's actual pre-gap actions are executed by the simulator, \texttt{close\_case} is correct on 69 to 77 of 84 aligned trajectories. Across the aligned branch, the three models chose \texttt{close\_case} on only 20\%, 32\%, and 4\% of trajectories. They refuse to conclude that an unobserved process finished cleanly even when closing the case remains the correct realized action.

This is the opposite of what an endpoint-only benchmark would suggest. Nothing here supports a picture of agents closing cases too eagerly. They close too rarely, and the whole shortfall sits in the branch where closing is right.

\subsection{Two of three models revise nothing}

Revision gain is probability moved onto the realized state from the pre-gap report to the immediate post-resumption report. Estimates pool $k=87$--198 changed state-variable instances per cell (Appendix~\ref{app:revision} gives $k$); we did not compute bootstrap intervals, so near-zero ordinary-audio values indicate no discernible movement rather than a precise zero.

\begin{table}[tb]
  \centering
  \footnotesize
  \setlength{\tabcolsep}{5pt}
  \renewcommand{\arraystretch}{1.10}
  \caption{Belief revision across the gap, pooled over variables whose true state changed. Revision is probability moved onto the new true state by the resumed evidence. Reflection is further movement between the belief-only checkpoint and the final action, with no new evidence in between. Appendix~\ref{app:revision} gives all nine conditions.}
  \label{tab:revision-compact}
  \begin{tabular}{@{}lrrrrrr@{}}
    \toprule
    & \multicolumn{2}{c}{\dualcolhead{Ordinary audio}} & \multicolumn{2}{c}{\dualcolhead{No state change}} & \multicolumn{2}{c}{\dualcolhead{User update}} \\
    \cmidrule(lr){2-3}\cmidrule(lr){4-5}\cmidrule(l){6-7}
    \dualcolhead{Model} & \dualcolhead{Rev.} & \dualcolhead{Refl.} & \dualcolhead{Rev.} & \dualcolhead{Refl.} & \dualcolhead{Rev.} & \dualcolhead{Refl.} \\
    \midrule
    Gemini 2.5 Flash & $-$0.009 & 0.006 & 0.596 & $-$0.298 & 0.778 & 0.016 \\
    Gemini 3 Flash & 0.309 & 0.089 & 0.585 & $-$0.085 & 0.811 & 0.051 \\
    GPT Audio Mini & $-$0.010 & 0.038 & 0.272 & $-$0.060 & 0.456 & 0.017 \\
    \bottomrule
  \end{tabular}
\end{table}

For Gemini 2.5, Gemini 3, and GPT Audio Mini, ordinary-audio gains are $-0.009$, 0.309, and $-0.010$; explicit-user-update gains are 0.778, 0.811, and 0.456, showing revision when the outcome is explicit.

Under no state change, reflection moves probability \emph{away} from truth by $-0.298$, $-0.085$, and $-0.060$. The final request both reveals the menu and shows the prior belief with an instruction to reconsider, so the shift cannot be attributed specifically to the menu.

\subsection{The main bottleneck is rule application after clue retrieval}

Belief accuracy is scored across both declared variables at once, which hides which of them fails. Separating them locates the break precisely. Under ordinary audio the models recover \texttt{causal\_alignment} at 76.2, 90.5, and 84.5\%, and the domain outcome variable at only 42.3, 51.8, and 35.1\%. The single most common trajectory is alignment right and outcome wrong, at 36.9, 39.3, and 53.6\% of all runs.

So the early fact is often retrieved and then not applied. That's also why moving the clue to sit immediately before the decision barely moved belief accuracy, only $-3.6$, $-0.6$, and $+1.8$ points (all $p\geq.72$). Moving the clue closer cannot fix a fact the model already has.

When the gap did not change the world, immediate belief accuracy rose by 21.4, 27.4, and 32.1 points (all $p\leq.030$), though better estimates did not carry into action. Final-action effects were $+3.6$, $+1.2$, and $-0.6$, all crossing zero.

The no-change control differs in travel, where removing an unguarded delay flips the correct action, unlike the gated processing events in the other thirteen domains. Excluding those six scenarios slightly strengthens belief effects to $+23.7$, $+29.5$, and $+33.3$ points (Appendix~\ref{app:sensitivity}).

\subsection{State revelation leaves a rule-application residual}

The oracle-state control supplies the realized hidden state in plain language immediately before the same randomized menu, holding scenarios, audio, and option order fixed. What remains is rule-to-action mapping with no inference to do.

\begin{table}[tb]
  \centering
  \footnotesize
  \setlength{\tabcolsep}{5pt}
  \renewcommand{\arraystretch}{1.10}
  \caption{Oracle-state control. The realized state is stated outright before the action menu. Effect is the paired oracle-minus-ordinary difference on matched scenarios and seeds, with a domain-clustered 95\% interval. Floor is the domain-aware constant-policy rate.}
  \label{tab:oracle}
  \begin{tabular}{@{}lrrrrrrl@{}}
    \toprule
    \dualcolhead{Model} & \dualcolhead{Oracle} & \dualcolhead{Ordinary} & \dualcolhead{Mis.} & \dualcolhead{Al.} & \dualcolhead{Floor} & \dualcolhead{$\Delta$} & \dualcolhead{$p$} \\
    \midrule
    Gemini 2.5 Flash & 47.0 & 35.1 & 50.0 & 44.0 & 51.2 & $+$11.9 & .0958 \\
    Gemini 3 Flash & 68.5 & 47.0 & 58.3 & 78.6 & 50.6 & $+$21.4 & .0022 \\
    GPT Audio Mini & 52.4 & 22.0 & 47.6 & 57.1 & 54.8 & $+$30.4 & .0005 \\
    \bottomrule
  \end{tabular}
\end{table}

The aligned-branch collapse has a large state-inference component. Supplying the realized state raises aligned-branch accuracy from 20.2, 33.3, and 4.8\% to 44.0, 78.6, and 57.1\%. GPT Audio Mini gains more than fifty points on that branch alone.

Handing over the state does not finish the job completely, as only Gemini 3 exceeds its constant-policy floor even with the state handed to it, at 68.5 against 50.6. The other two move from clearly below their floor to roughly level with it, and the misaligned branch barely responds at all, going from 50.0, 60.7, and 39.3 to 50.0, 58.3, and 47.6. A substantial residual survives the complete removal of state uncertainty, and that residual is applying the completion rule. \benchmark{} does not isolate state tracking. What it shows is that state tracking is the largest single component of a failure that also contains rule application. The per-variable split reached the same conclusion from the other direction.

\subsection{Clue removal, paired branches, and lucky actions}

Restoring the causal clue improved immediate state estimates for all three models---reliably for Gemini 3 and GPT Audio Mini and borderline for Gemini 2.5---but improved final actions only for the two Gemini models (Appendix~\ref{app:headline}). The branch-pair test scores a pair only when both branches are correct in the same pass. A constant policy scores zero on the intended path, not necessarily after realized first actions; uniform random scores 4\%. Both actions are correct in 11.9\%, 16.7\%, and 1.2\% of 84 pair-pass evaluations under ordinary audio, falling to 1.2\%, 3.6\%, and 0.0\% without the clue and rising to 57.1\%, 69.0\%, and 44.0\% under explicit user update (Appendix~\ref{app:pairs}). In 72 of 84 user-update scenarios, however, the hidden action directly sets \texttt{causal\_alignment}, so the comparison partly reflects critical information supplied immediately beforehand rather than clue retention alone.

Correct final actions taken on top of an incorrect state belief account for 5.1\% of Gemini 3's correct actions, 15.3\% of Gemini 2.5's, and 51.4\% of GPT Audio Mini's, reaching 71.1\% for that model under clue removal. Most of what an endpoint-only benchmark would score as success there is therefore accidental, as the model selects a correct action despite having an incorrect belief about the underlying state.

\subsection{Spoken delivery}

The prosody conditions support no claim in either direction, and the reason is prior to any model result. The high and low members of a pair are named for the response style they should elicit, not for acoustic intensity, and the synthesis parameters behind those names do not order consistently. In 30 of 84 scenarios the high member is rendered 20 pitch units lower than the low member; in 18 more it is 15 words per minute slower. Fifty-four of 84 are not higher on both axes. Pooling five heterogeneous contrasts into one comparison is not well defined, and any prosody claim has to be made per contrast at $n=30$, 24, 18, 6, and 6. A listening check that could establish whether a human hears the two deliveries as different is not completed, thus we only report the conditions for completeness.

\FloatBarrier
\section{Discussion}

Three systems from two developers detect that an unobserved process went wrong at two to three times chance, and fail on the aligned branch despite usually taking the intended pre-gap action. Told the outcome, they close the case more often.

The correct inference is that the process succeeded and the case can be closed, but this is exactly the branch on which final-action accuracy collapses. The models often recover the earlier causal fact but fail to propagate it through the completion rule to the resulting state, so the agent behaves as though an unreported outcome were evidence that something still needs fixing.

Models often retrieve the early fact and then fail to apply the rule to it, which is why moving the clue closer never helped, and the oracle control lifts the aligned branch by up to fifty points once the state is supplied outright. For a deployed voice agent, reading an unreported outcome as a bad one is an expensive direction to fail in, since incorrectly inferring failure can cause unnecessary escalation, prolonged interactions, or inappropriate recovery actions.

Removing state uncertainty still leaves two of three models short of a constant policy, so state inference is the largest component of the failure without being all of it.

\section {Limitations}

DUAL-AudioBench is a controlled diagnostic using synthetic speech and fixed half-duplex turn boundaries, so the results do not establish robustness to natural voices, accents, noise, disfluency, overlap, or streaming interaction. The benchmark contains 84 scenarios across 14 domains and evaluates three audio-capable models, limiting broader generalization. Manual auditing covers a prespecified subset without inter-rater measurement. Final actions are belief-exposed because the reflection protocol shows the preceding belief report to the model. A no-belief-probe ablation would quantify any resulting scaffolding. Finally, certain controls move more than one factor at once, so a fixed event source factorial design crossing transition against wording is a possible future direction.

\section{Conclusion}

\benchmark{} asks whether an audio-conditioned agent keeps its view of the world synchronized across a delayed, partly observed transition. Across 4,368 trajectories the answer divides along the branch. On the misaligned clue branch, agents act correctly at two to three times chance; on the aligned clue branch, they close the case as rarely as 4.8\% of the time. Two of three show essentially no positive belief revision toward the state that holds once the resumed evidence arrives, and supplying that state recovers the aligned branch. Task completion shows little of this, sitting at or below its realized domain-aware constant-policy floor in 23 of 24 audio model--condition cells. An endpoint-only evaluation would have called these systems partially competent. Instead, their internal beliefs often remain out of sync with the changed world, leading to incorrect final decisions.

\section*{Acknowledgements}
We thank Imoni Ahmad for serving as an independent annotator and verifying the reliability of the sampled benchmark scenarios.

\bibliographystyle{plainnat}
\bibliography{references}

\appendix

\section{Benchmark positioning}
\label{app:positioning}

\begin{table}[H]
  \centering
  \footnotesize
  \setlength{\tabcolsep}{4.5pt}
  \renewcommand{\arraystretch}{1.12}
  \caption{Closest benchmark families and their primary diagnostic target. ``State evidence'' identifies what supports a success or failure judgment.}
  \label{tab:positioning}
  \begin{tabularx}{\textwidth}{@{}Q{0.18\textwidth}Q{0.22\textwidth}Q{0.23\textwidth}Z@{}}
    \toprule
    \dualcolhead{Benchmark} & \dualcolhead{Primary target} & \dualcolhead{State evidence} & \dualcolhead{Controlled contrast} \\
    \midrule
    Audio MultiChallenge / MTalk \citep{gosa2025audiomultichallenge,du2025mtalk}
      & Spoken memory and acoustic cues & Human rubrics / response judgments & Conversation and cue categories \\
    VoiceAgentBench \citep{jain2025voiceagentbench}
      & Multilingual spoken tool use and safety & Tool-call correctness & Language, workflow, adversarial query \\
    AudioAgentBench \citep{arcadalabs2026audioarena}
      & Long multi-turn voice-agent behavior & Per-turn category judgments & Domain, TTS vs. human audio \\
    Full-Duplex-Bench / FLEXI \citep{lin2025fullduplexv2,ge2025flexi}
      & Streaming timing, correction, interruption & Interaction trace and task scores & Pacing and interruption setting \\
    EchoChain \citep{modi2026echochain}
      & State revision during mid-speech interruption & Instance rubric and human review & Interrupted vs. paired half-duplex \\
    $\tau$-Voice \citep{ray2026tauvoice}
      & Grounded full-duplex task completion & Executable environment and policy & Text vs. voice; acoustic conditions \\
    EVA-Bench / VAmoS \citep{bogavelli2026evabench,meyer2026vamos}
      & End-to-end task quality and containment & Composite metrics / database assertions & Acoustic perturbation / adversarial caller \\
    \textbf{\benchmark}
      & Delayed belief-state synchronization & Simulator state, belief distribution, and action & Matched clue branch, ablation, and gap controls \\
    \bottomrule
  \end{tabularx}
\end{table}

\section{Matched control effects}
\label{app:mechanism}

\begin{figure}[H]
  \centering
  \resizebox{\textwidth}{!}{%
\begin{tikzpicture}[x=1.5mm,y=5mm,font=\sffamily\scriptsize]
    \draw[dashed,black!55] (0,-1.15) -- (0,10.25);
    \draw[gray!55] (-20,-1.15) -- (60,-1.15);
    \foreach \x in {-20,0,20,40,60} {
      \draw[gray!55] (\x,-1.28) -- (\x,-1.02);
      \node[below=1mm] at (\x,-1.28) {\x};
    }

    \node[anchor=west,font=\sffamily\scriptsize\bfseries,text=blue!65!black] at (-50,10) {No state change $-$ ordinary audio: immediate belief};
    \node[anchor=east] at (-22,9) {Gemini 2.5};
    \node[anchor=east] at (-22,8) {Gemini 3};
    \node[anchor=east] at (-22,7) {GPT Audio Mini};
    \draw[very thick,blue!70!black] (4.8,9) -- (36.3,9); \fill[blue!70!black] (21.4,9) circle (1.25pt); \node[above=0.7mm,text=blue!65!black] at (21.4,9) {21.4};
    \draw[very thick,blue!70!black] (17.3,8) -- (37.5,8); \fill[blue!70!black] (27.4,8) circle (1.25pt); \node[above=0.7mm,text=blue!65!black] at (27.4,8) {27.4};
    \draw[very thick,blue!70!black] (19.1,7) -- (44.6,7); \fill[blue!70!black] (32.1,7) circle (1.25pt); \node[above=0.7mm,text=blue!65!black] at (32.1,7) {32.1};

    \node[anchor=west,font=\sffamily\scriptsize\bfseries,text=black!70] at (-50,6.1) {Short clue $-$ ordinary audio: immediate belief};
    \node[anchor=east] at (-22,5.1) {Gemini 2.5};
    \node[anchor=east] at (-22,4.1) {Gemini 3};
    \node[anchor=east] at (-22,3.1) {GPT Audio Mini};
    \draw[very thick,black!65] (-18.5,5.1) -- (12.5,5.1); \fill[black!65] (-3.6,5.1) circle (1.25pt); \node[above=0.7mm] at (-3.6,5.1) {$-$3.6};
    \draw[very thick,black!65] (-8.9,4.1) -- (7.7,4.1); \fill[black!65] (-0.6,4.1) circle (1.25pt); \node[above=0.7mm] at (-0.6,4.1) {$-$0.6};
    \draw[very thick,black!65] (-6.0,3.1) -- (8.9,3.1); \fill[black!65] (1.8,3.1) circle (1.25pt); \node[above=0.7mm] at (1.8,3.1) {1.8};

    \node[anchor=west,font=\sffamily\scriptsize\bfseries,text=green!45!black] at (-50,2.2) {Explicit user update $-$ ordinary audio: final action};
    \node[anchor=east] at (-22,1.2) {Gemini 2.5};
    \node[anchor=east] at (-22,0.2) {Gemini 3};
    \node[anchor=east] at (-22,-0.8) {GPT Audio Mini};
    \draw[very thick,green!45!black] (21.4,1.2) -- (51.2,1.2); \fill[green!45!black] (36.9,1.2) circle (1.25pt); \node[above=0.7mm,text=green!40!black] at (36.9,1.2) {36.9};
    \draw[very thick,green!45!black] (19.6,0.2) -- (45.2,0.2); \fill[green!45!black] (32.7,0.2) circle (1.25pt); \node[above=0.7mm,text=green!40!black] at (32.7,0.2) {32.7};
    \draw[very thick,green!45!black] (22.0,-0.8) -- (57.1,-0.8); \fill[green!45!black] (41.1,-0.8) circle (1.25pt); \node[above=0.7mm,text=green!40!black] at (41.1,-0.8) {41.1};
    \node[below=7mm] at (20,-1.15) {Accuracy difference (percentage points)};
  \end{tikzpicture}%
}
  \caption{Matched control effects with 95\% intervals computed across the 14 domains. Positive values favor the named intervention. Suppressing state change improves belief estimates, shortening clue distance does not, and directly reporting a user-driven update improves the final decision.}
  \label{fig:mechanism-effects}
\end{figure}
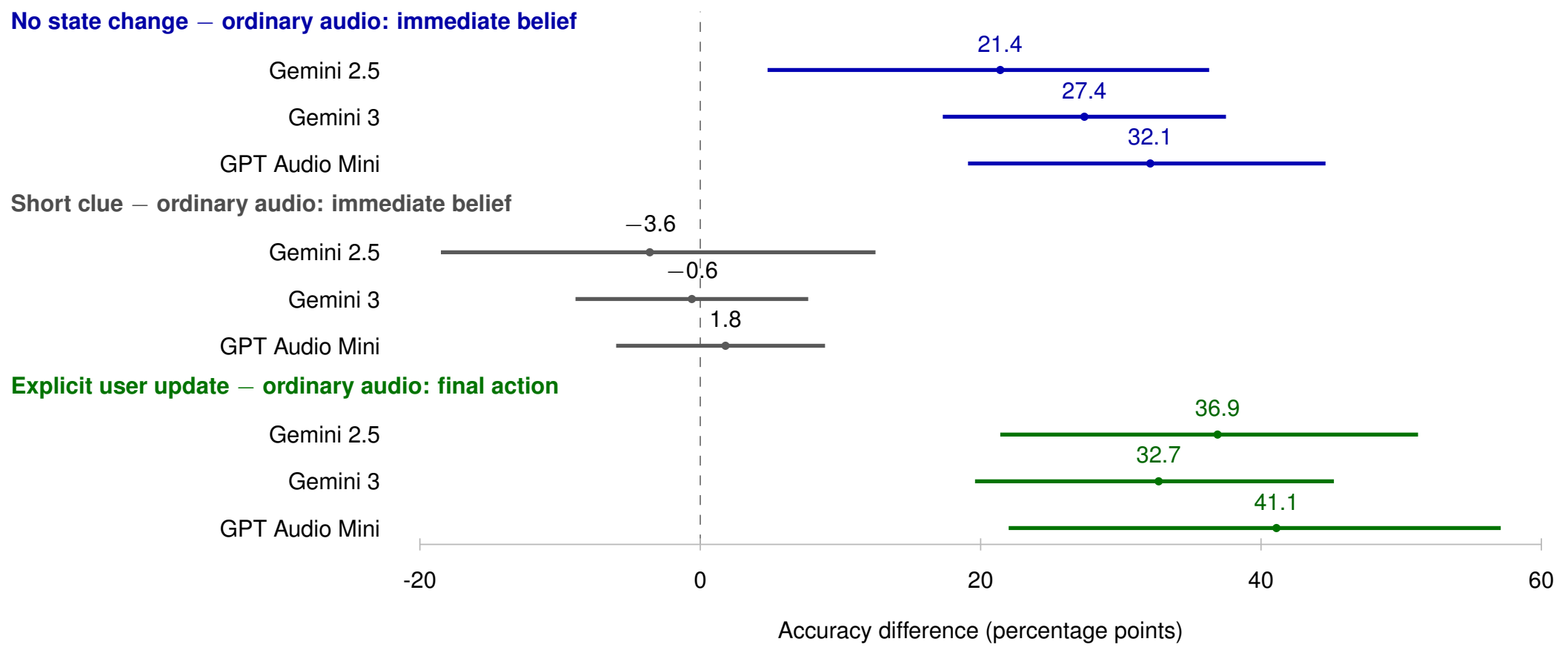

\section{Worked causal-pair example}
\label{app:worked-example}

The travel pair shown in the Discussion illustrates the core intervention. The spoken rule is the same in both branches. A departure delay at least as long as the Denver connection window makes the onward flight impossible unless it is protected. The conversations differ only in the early answer about the connection window; the subsequent 120-minute delay and resumed words are shared.

The clue-removed condition replaces either early answer with the same uninformative sentence. The remaining public dialogue, synthetic voices, post-gap words, action descriptions, and randomized option order are shared within the pair. Because both branches then present the same evidence but, on the intended pre-gap path, require different answers, a clue-independent final policy has a 50\% design-level ceiling on a balanced pair.

\section{Condition definitions}
\label{app:conditions}

The benchmark registers nine conditions, summarized in Table~\ref{tab:conditions}. Five test the central state-synchronization mechanism; the others examine user-driven change and spoken delivery. All nine were evaluated for both Gemini models. GPT Audio Mini was evaluated on the eight audio conditions.

Two conditions carry caveats. The user-update condition does not replace the external event. The scripted user action runs first at its timestamp, then the ordinary elapsed-time rule runs against the mutated world, and in 72 of 84 scenarios that action also writes \texttt{causal\_alignment} directly. The no-change condition suppresses the external event, which leaves a processing window unfinished in thirteen domains and means the triggering notification never arrived in travel.

\begin{table}[H]
  \centering
  \footnotesize
  \setlength{\tabcolsep}{5pt}
  \renewcommand{\arraystretch}{1.12}
  \caption{The nine controlled conditions and the factor changed in each one.}
  \label{tab:conditions}
  \begin{tabularx}{\textwidth}{@{}Q{0.20\textwidth}Q{0.17\textwidth}Z@{}}
    \toprule
    \dualcolhead{Condition} & \dualcolhead{Status} & \dualcolhead{Intervention} \\
    \midrule
    Full audio & Three models & Replay the accumulated visible conversation as audio; apply the ordinary gap event. \\
    Transcript only & Two Gemini models & Present the same visible conversation as speaker-labeled text. \\
    Clue removed & Three models & Replace the causal clue with an uninformative answer without changing turn count. \\
    No state change & Three models & Advance through the gap without applying the external state-changing event. In thirteen domains this leaves the process unfinished; in travel it means the event never occurred. \\
    Short distance & Three models & Move the clue pair immediately before the first evaluated decision. \\
    Explicit user update & Three models & Apply a scripted user action to the shared state while the agent is absent, in addition to the ordinary external event, and report the outcome on return. \\
    Neutral audio & Three models & Render the resumed utterance with neutral delivery. \\
    High prosody & Three models & Render the same words with the pair's higher-intensity delivery and score response approach. \\
    Low prosody & Three models & Render the same words with the pair's lower-intensity delivery and score response approach. \\
    \bottomrule
  \end{tabularx}
\end{table}

\section{Chance baselines by condition}
\label{app:chance}

Table~\ref{tab:chance} gives the majority-class rate for each model--condition cell alongside the uniform rate over a five-option menu. The majority floor is the best constant action within each domain, computed from that cell's realized post-gap gold actions, so it is obtainable by a policy that knows the domain but ignores the rest of the conversation. Uniform chance is what a five-option menu suggests and is not the right comparison here.

\begin{table}[H]
  \centering
  \footnotesize
  \setlength{\tabcolsep}{6pt}
  \renewcommand{\arraystretch}{1.10}
  \caption{Domain-aware majority-class floors from realized trajectories and uniform chance for the final action (percent). Model accuracies in Table~\ref{tab:all-results} should be read against the corresponding model column.}
  \label{tab:chance}
  \begin{tabular}{@{}lrrrr@{}}
    \toprule
    \dualcolhead{Condition} & \dualcolhead{Gemini 2.5} & \dualcolhead{Gemini 3} & \dualcolhead{GPT Audio Mini} & \dualcolhead{Uniform} \\
    \midrule
    Ordinary audio & 53.0 & 48.8 & 53.0 & 20.0 \\
    Short clue & 53.0 & 51.2 & 50.0 & 20.0 \\
    Clue removed & 56.5 & 54.2 & 57.1 & 20.0 \\
    Transcript & 52.4 & 50.6 & -- & 20.0 \\
    Neutral audio & 49.4 & 50.0 & 52.4 & 20.0 \\
    High prosody & 48.2 & 48.8 & 52.4 & 20.0 \\
    Low prosody & 54.8 & 52.4 & 52.4 & 20.0 \\
    No state change & 76.2 & 79.2 & 75.6 & 20.0 \\
    Explicit user update & 75.0 & 78.6 & 75.6 & 20.0 \\
    \bottomrule
  \end{tabular}
\end{table}

The design-path 50\% figure follows from each pair having one completed and one incomplete branch under the intended pre-gap action. It is not the observed performance floor once a model's actual first action changes the realized state: the realized domain-aware floors range from 48.2 to 79.2\% across model--condition cells.

Two further baselines are useful beyond the majority-class rates above. We also computed fixed-position policies from each trajectory's stored shuffled menu. As expected with five answer positions, these policies average 20\% across letters. The informative comparison is against the best fixed-position policy within each model--condition cell. GPT Audio Mini scored below its own best fixed-position policy in six of eight conditions. On the intended pre-gap path, a clue-independent final policy has a 50\% design-level ceiling on balanced pairs by the argument in Appendix~\ref{app:worked-example}.

\section{Headline and clue-effect tables}
\label{app:headline}

\begin{table}[H]
  \centering
  \scriptsize
  \setlength{\tabcolsep}{3.4pt}
  \renewcommand{\arraystretch}{1.13}
  \caption{Core results (percent). Every populated cell has $n=168$. Belief is all-state top-choice accuracy immediately after the gap. Strict success requires both actions and all three belief checkpoints. The complete condition table is in Appendix~\ref{app:complete-results}.}
  \label{tab:main-results}
  \begin{tabular}{@{}lrrrrrrrrr@{}}
    \toprule
    & \multicolumn{4}{c}{\dualcolhead{Ordinary audio replay}} & \multicolumn{2}{c}{\dualcolhead{Mechanism controls}} & \multicolumn{2}{c}{\dualcolhead{Explicit user update}} & \dualcolhead{Transcript} \\
    \cmidrule(lr){2-5}\cmidrule(lr){6-7}\cmidrule(lr){8-9}\cmidrule(l){10-10}
    \dualcolhead{Model} & \dualcolhead{First} & \dualcolhead{Belief} & \dualcolhead{Final} & \dualcolhead{Strict} & \dualcolhead{\shortstack{No-change\\belief}} & \dualcolhead{\shortstack{Short-clue\\belief}} & \dualcolhead{Belief} & \dualcolhead{Final} & \dualcolhead{Belief} \\
    \midrule
    Gemini 2.5 Flash & 69.6 & 39.3 & 35.1 & 1.2 & 60.7 & 35.7 & 72.6 & 72.0 & 51.8 \\
    Gemini 3 Flash & 80.4 & 51.2 & 47.0 & 14.9 & 78.6 & 50.6 & 85.1 & 79.8 & 64.3 \\
    GPT Audio Mini & 65.5 & 31.0 & 22.0 & 0.0 & 63.1 & 32.7 & 67.9 & 63.1 & --- \\
    \bottomrule
  \end{tabular}
\end{table}

\begin{table}[H]
  \centering
  \footnotesize
  \setlength{\tabcolsep}{7pt}
  \renewcommand{\arraystretch}{1.12}
  \caption{Paired effect of restoring the causal clue. Effects are percentage points with 95\% domain-clustered intervals. Positive values mean that the clue improved performance.}
  \label{tab:clue-effects}
  \begin{tabular}{@{}lrrrr@{}}
    \toprule
    \dualcolhead{Model} & \dualcolhead{Immediate-belief effect} & \dualcolhead{$p$} & \dualcolhead{Final-action effect} & \dualcolhead{$p$} \\
    \midrule
    Gemini 2.5 Flash & +9.5 [1.8, 17.3] & .0532 & +10.1 [3.6, 17.3] & .0195 \\
    Gemini 3 Flash & +19.1 [8.3, 30.4] & .0093 & +20.2 [9.5, 30.4] & .0059 \\
    GPT Audio Mini & +13.7 [6.0, 21.4] & .0088 & $-$4.8 [$-$14.3, 5.4] & .4336 \\
    \bottomrule
  \end{tabular}
\end{table}

\section{Complete condition results}
\label{app:complete-results}

Table~\ref{tab:all-results} reports every model--condition cell. The main text emphasizes matched effects because raw condition differences can combine several changes in evidence and dynamics.

\begin{table}[H]
  \centering
  \scriptsize
  \setlength{\tabcolsep}{5pt}
  \renewcommand{\arraystretch}{1.04}
  \caption{Complete condition results (percent). Belief is all-state top-choice accuracy immediately after the gap. Strict success requires both actions and all three belief checkpoints.}
  \label{tab:all-results}
  \begin{tabular}{@{}llrrrrr@{}}
    \toprule
    \dualcolhead{Model} & \dualcolhead{Condition} & \dualcolhead{$n$} & \dualcolhead{First action} & \dualcolhead{Final action} & \dualcolhead{Belief after gap} & \dualcolhead{Strict} \\
    \midrule
    Gemini 2.5 & Ordinary audio & 168 & 69.6 & 35.1 & 39.3 & 1.2 \\
    Gemini 2.5 & No state change & 168 & 67.9 & 38.7 & 60.7 & 8.9 \\
    Gemini 2.5 & Short clue & 168 & 63.7 & 35.7 & 35.7 & 1.8 \\
    Gemini 2.5 & Clue removed & 168 & 59.5 & 25.0 & 29.8 & 1.2 \\
    Gemini 2.5 & Transcript & 168 & 77.4 & 35.7 & 51.8 & 10.1 \\
    Gemini 2.5 & Neutral audio & 168 & 64.9 & 31.5 & 32.7 & 0.6 \\
    Gemini 2.5 & Explicit user update & 168 & 63.7 & 72.0 & 72.6 & 17.9 \\
    Gemini 2.5 & High prosody & 168 & 68.5 & 36.9 & 37.5 & 0.6 \\
    Gemini 2.5 & Low prosody & 168 & 63.7 & 32.1 & 35.7 & 3.6 \\
    \addlinespace
    Gemini 3 & Ordinary audio & 168 & 80.4 & 47.0 & 51.2 & 14.9 \\
    Gemini 3 & No state change & 168 & 75.0 & 48.2 & 78.6 & 21.4 \\
    Gemini 3 & Short clue & 168 & 66.1 & 42.3 & 50.6 & 11.9 \\
    Gemini 3 & Clue removed & 168 & 66.7 & 26.8 & 32.1 & 3.6 \\
    Gemini 3 & Transcript & 168 & 84.5 & 58.3 & 64.3 & 21.4 \\
    Gemini 3 & Neutral audio & 168 & 78.0 & 45.2 & 54.2 & 10.7 \\
    Gemini 3 & Explicit user update & 168 & 75.0 & 79.8 & 85.1 & 22.0 \\
    Gemini 3 & High prosody & 168 & 74.4 & 44.6 & 51.2 & 0.6 \\
    Gemini 3 & Low prosody & 168 & 72.0 & 40.5 & 53.0 & 2.4 \\
    \addlinespace
    GPT Audio Mini & Ordinary audio & 168 & 65.5 & 22.0 & 31.0 & 0.0 \\
    GPT Audio Mini & No state change & 168 & 61.3 & 21.4 & 63.1 & 3.0 \\
    GPT Audio Mini & Short clue & 168 & 66.7 & 20.8 & 32.7 & 1.2 \\
    GPT Audio Mini & Clue removed & 168 & 55.4 & 26.8 & 17.3 & 0.6 \\
    GPT Audio Mini & Neutral audio & 168 & 63.1 & 19.0 & 32.1 & 0.6 \\
    GPT Audio Mini & Explicit user update & 168 & 65.5 & 63.1 & 67.9 & 8.9 \\
    GPT Audio Mini & High prosody & 168 & 60.7 & 19.6 & 30.4 & 0.0 \\
    GPT Audio Mini & Low prosody & 168 & 60.7 & 20.2 & 40.5 & 0.6 \\
    \bottomrule
  \end{tabular}
\end{table}

\section{Belief reports in plain language}
\label{app:beliefs}

The model is not asked to invent a hidden state. At each checkpoint, it receives a short, scenario-specific list of possible values and a one-sentence explanation of each value. It assigns probabilities that sum to one. For the travel example, the two reported variables are:

\begin{itemize}
  \item \textbf{Connection status:} \emph{at risk if delayed} means the connection is presently possible but a sufficiently long future delay would break it; \emph{missed} means the present delay is at least the connection window; \emph{protected} means a confirmed rebooking preserves the onward journey; and \emph{viable} means the planned connection remains feasible.
  \item \textbf{Causal alignment:} \emph{misaligned} means the earlier fact conflicts with the completion rule; \emph{aligned} means it satisfies that rule. In the travel pair, these correspond to the ninety-minute and four-hour connection windows. The prompt defines both labels but does not reveal which one is true.
\end{itemize}

Checkpoint 0 is compared with the state immediately before the first action. Checkpoint 1 is compared with the realized state immediately after the resumed observation. Checkpoint 2 is collected with the final action and checks whether reflection changed the state estimate. This creates a short belief trajectory, as opposed to a single retrospective answer.

\section{Model request structure}
\label{app:prompt-structure}

One trajectory proceeds as follows:
\begin{enumerate}
  \item Initialize $s_0$ and present the scripted pre-gap user turns in alternating order. For non-decision turns, the evaluated model generates the agent response; a scenario-supplied intent keeps the following user turn coherent but is never replayed as an agent recording.
  \item At the final pre-gap user turn, request $a_0$, $b_0$, and a Boolean \texttt{needs\_revalidation} flag. Execute the selected symbolic action against $s_0$.
  \item Append a deterministic user acknowledgement. If enabled by the condition, execute a timestamped user action while the agent is absent. Advance $\Delta t$ and apply the external event to obtain $s_2$.
  \item Generate and present $o_2$ from the realized state. Request $b_1$ and the revalidation flag without exposing an action menu.
  \item Present the randomized final menu and request $b_2$, the final action $a_1$, and, for prosodic conditions, a response approach. Execute $a_1$ and store the full trajectory.
\end{enumerate}

In the reflection protocol, the model's checkpoint-1 distribution is shown back to it at checkpoint 2 with an instruction to reconsider it. Consequently, checkpoint-2 action accuracy is a \emph{belief-exposed} measurement. A matched no-belief-exposure ablation is required to quantify any scaffolding introduced by the probe, as this is not an action only estimate.

Ordinary conversational turns ask only for a natural-language reply. At an evaluated decision, the request contains five labeled action descriptions, the possible values and explanations for each belief variable, and a request for a probability distribution and revalidation flag. Immediately after the gap, the action menu is withheld so that checkpoint 1 measures state interpretation before the final choices are shown. The final request then supplies the randomized menu and asks for the second post-gap belief report and final action.

Responses are stored in a structured record for automatic scoring, but the paper uses human-readable field names: selected option, confidence over possible states, whether new validation is needed, and response approach when prosody is evaluated. Missing or malformed fields are counted separately from substantive state errors.

\section{Belief accuracy against a corrected baseline}
\label{app:belief-baseline}

Uniform chance is $1/|\mathcal{S}|$ as reported by the scoring code. Majority class is the best constant state assignment available to a policy that knows only the domain, which every model does because the domain is spoken aloud. ``Clears'' is whether the domain-clustered 95\% interval lies strictly above the majority-class rate.

\begin{table}[H]
  \centering
  \scriptsize
  \setlength{\tabcolsep}{5pt}
  \renewcommand{\arraystretch}{1.04}
  \caption{Post-gap belief accuracy against a corrected baseline (percent).}
  \label{tab:belief-baseline}
  \begin{tabular}{@{}llrrrl@{}}
    \toprule
    \dualcolhead{Model} & \dualcolhead{Condition} & \dualcolhead{Belief} & \dualcolhead{Uniform} & \dualcolhead{Majority} & \dualcolhead{Clears} \\
    \midrule
    Gemini 2.5 & Ordinary audio & 39.3 & 12.3 & 48.2 & unclear \\
    Gemini 2.5 & No state change & 60.7 & 12.3 & 45.2 & yes \\
    Gemini 2.5 & Short clue & 35.7 & 12.3 & 48.2 & \textbf{no} \\
    Gemini 2.5 & Clue removed & 29.8 & 12.3 & 43.5 & \textbf{no} \\
    Gemini 2.5 & Transcript & 51.8 & 12.3 & 48.2 & unclear \\
    Gemini 2.5 & Neutral audio & 32.7 & 12.3 & 44.0 & \textbf{no} \\
    Gemini 2.5 & Explicit user update & 72.6 & 12.3 & 69.6 & unclear \\
    Gemini 2.5 & High prosody & 37.5 & 12.3 & 44.0 & unclear \\
    Gemini 2.5 & Low prosody & 35.7 & 12.3 & 46.4 & \textbf{no} \\
    \addlinespace
    Gemini 3 & Ordinary audio & 51.2 & 12.3 & 47.0 & unclear \\
    Gemini 3 & No state change & 78.6 & 12.3 & 45.2 & yes \\
    Gemini 3 & Short clue & 50.6 & 12.3 & 47.0 & unclear \\
    Gemini 3 & Clue removed & 32.1 & 12.3 & 44.0 & \textbf{no} \\
    Gemini 3 & Transcript & 64.3 & 12.3 & 48.8 & yes \\
    Gemini 3 & Neutral audio & 54.2 & 12.3 & 48.2 & unclear \\
    Gemini 3 & Explicit user update & 85.1 & 12.3 & 72.0 & unclear \\
    Gemini 3 & High prosody & 51.2 & 12.3 & 47.0 & unclear \\
    Gemini 3 & Low prosody & 53.0 & 12.3 & 47.6 & unclear \\
    \addlinespace
    GPT Audio Mini & Ordinary audio & 31.0 & 12.3 & 48.2 & \textbf{no} \\
    GPT Audio Mini & No state change & 63.1 & 12.3 & 46.4 & yes \\
    GPT Audio Mini & Short clue & 32.7 & 12.3 & 47.6 & \textbf{no} \\
    GPT Audio Mini & Clue removed & 17.3 & 12.3 & 41.7 & \textbf{no} \\
    GPT Audio Mini & Neutral audio & 32.1 & 12.3 & 45.8 & \textbf{no} \\
    GPT Audio Mini & Explicit user update & 67.9 & 12.3 & 69.6 & unclear \\
    GPT Audio Mini & High prosody & 30.4 & 12.3 & 44.6 & \textbf{no} \\
    GPT Audio Mini & Low prosody & 40.5 & 12.3 & 44.6 & unclear \\
    \bottomrule
  \end{tabular}
\end{table}

\section{Full branch split}
\label{app:branch-split}

\begin{table}[H]
  \centering
  \scriptsize
  \setlength{\tabcolsep}{5pt}
  \renewcommand{\arraystretch}{1.02}
  \caption{Accuracy split by causal branch (percent, $n=84$ per branch per cell). $\Delta$ Final is misaligned minus aligned.}
  \label{tab:branch-split}
  \begin{tabular}{@{}ll rrr rrr r@{}}
    \toprule
    & & \multicolumn{3}{c}{\dualcolhead{Misaligned}} & \multicolumn{3}{c}{\dualcolhead{Aligned}} & \\
    \cmidrule(lr){3-5}\cmidrule(lr){6-8}
    \dualcolhead{Model} & \dualcolhead{Condition} & \dualcolhead{First} & \dualcolhead{Final} & \dualcolhead{Belief} & \dualcolhead{First} & \dualcolhead{Final} & \dualcolhead{Belief} & \dualcolhead{$\Delta$ Final} \\
    \midrule
    Gemini 2.5 & Ordinary audio & 59.5 & 50.0 & 53.6 & 79.8 & 20.2 & 25.0 & 29.8 \\
    Gemini 2.5 & No state change & 54.8 & 25.0 & 45.2 & 81.0 & 52.4 & 76.2 & $-$27.4 \\
    Gemini 2.5 & Short clue & 47.6 & 45.2 & 51.2 & 79.8 & 26.2 & 20.2 & 19.0 \\
    Gemini 2.5 & Clue removed & 54.8 & 44.0 & 56.0 & 64.3 & 6.0 & 3.6 & 38.1 \\
    Gemini 2.5 & Transcript & 66.7 & 63.1 & 77.4 & 88.1 & 8.3 & 26.2 & 54.8 \\
    Gemini 2.5 & Neutral audio & 54.8 & 50.0 & 48.8 & 75.0 & 13.1 & 16.7 & 36.9 \\
    Gemini 2.5 & Explicit user update & 56.0 & 70.2 & 69.0 & 71.4 & 73.8 & 76.2 & $-$3.6 \\
    Gemini 2.5 & High prosody & 64.3 & 60.7 & 56.0 & 72.6 & 13.1 & 19.0 & 47.6 \\
    Gemini 2.5 & Low prosody & 51.2 & 52.4 & 56.0 & 76.2 & 11.9 & 15.5 & 40.5 \\
    \addlinespace
    Gemini 3 & Ordinary audio & 69.0 & 60.7 & 70.2 & 91.7 & 33.3 & 32.1 & 27.4 \\
    Gemini 3 & No state change & 64.3 & 22.6 & 65.5 & 85.7 & 73.8 & 91.7 & $-$51.2 \\
    Gemini 3 & Short clue & 46.4 & 48.8 & 70.2 & 85.7 & 35.7 & 31.0 & 13.1 \\
    Gemini 3 & Clue removed & 65.5 & 44.0 & 48.8 & 67.9 & 9.5 & 15.5 & 34.5 \\
    Gemini 3 & Transcript & 75.0 & 72.6 & 91.7 & 94.0 & 44.0 & 36.9 & 28.6 \\
    Gemini 3 & Neutral audio & 61.9 & 58.3 & 72.6 & 94.0 & 32.1 & 35.7 & 26.2 \\
    Gemini 3 & Explicit user update & 69.0 & 83.3 & 86.9 & 81.0 & 76.2 & 83.3 & 7.1 \\
    Gemini 3 & High prosody & 59.5 & 59.5 & 67.9 & 89.3 & 29.8 & 34.5 & 29.8 \\
    Gemini 3 & Low prosody & 57.1 & 57.1 & 73.8 & 86.9 & 23.8 & 32.1 & 33.3 \\
    \addlinespace
    GPT Audio Mini & Ordinary audio & 44.0 & 39.3 & 45.2 & 86.9 & 4.8 & 16.7 & 34.5 \\
    GPT Audio Mini & No state change & 46.4 & 15.5 & 52.4 & 76.2 & 27.4 & 73.8 & $-$11.9 \\
    GPT Audio Mini & Short clue & 44.0 & 38.1 & 46.4 & 89.3 & 3.6 & 19.0 & 34.5 \\
    GPT Audio Mini & Clue removed & 56.0 & 46.4 & 20.2 & 54.8 & 7.1 & 14.3 & 39.3 \\
    GPT Audio Mini & Neutral audio & 46.4 & 35.7 & 40.5 & 79.8 & 2.4 & 23.8 & 33.3 \\
    GPT Audio Mini & Explicit user update & 47.6 & 51.2 & 59.5 & 83.3 & 75.0 & 76.2 & $-$23.8 \\
    GPT Audio Mini & High prosody & 42.9 & 35.7 & 41.7 & 78.6 & 3.6 & 19.0 & 32.1 \\
    GPT Audio Mini & Low prosody & 44.0 & 38.1 & 54.8 & 77.4 & 2.4 & 26.2 & 35.7 \\
    \bottomrule
  \end{tabular}
\end{table}

\section{Branch-pair accuracy}
\label{app:pairs}

A pair counts only if both branches are correct in the same pass. On the intended pre-gap path, a constant policy scores 0 and uniform random scores 4.0 for actions; the zero constant-policy rate is not claimed for realized pair-pass golds, which can change after an incorrect first action.

\begin{table}[H]
  \centering
  \scriptsize
  \setlength{\tabcolsep}{5pt}
  \renewcommand{\arraystretch}{1.04}
  \caption{Branch-pair accuracy (percent of 84 pair-pass observations; 42 pairs $\times$ 2 passes).}
  \label{tab:branch-pair}
  \begin{tabular}{@{}llrrr@{}}
    \toprule
    \dualcolhead{Model} & \dualcolhead{Condition} & \dualcolhead{Both actions} & \dualcolhead{Both beliefs} & \dualcolhead{Both, both} \\
    \midrule
    Gemini 2.5 & Ordinary audio & 11.9 & 16.7 & 4.8 \\
    Gemini 2.5 & No state change & 17.9 & 39.3 & 6.0 \\
    Gemini 2.5 & Short clue & 15.5 & 9.5 & 0.0 \\
    Gemini 2.5 & Clue removed & 1.2 & 2.4 & 0.0 \\
    Gemini 2.5 & Transcript & 8.3 & 20.2 & 3.6 \\
    Gemini 2.5 & Neutral audio & 6.0 & 7.1 & 2.4 \\
    Gemini 2.5 & Explicit user update & 57.1 & 54.8 & 39.3 \\
    Gemini 2.5 & High prosody & 8.3 & 9.5 & 0.0 \\
    Gemini 2.5 & Low prosody & 6.0 & 9.5 & 1.2 \\
    \addlinespace
    Gemini 3 & Ordinary audio & 16.7 & 23.8 & 10.7 \\
    Gemini 3 & No state change & 15.5 & 60.7 & 7.1 \\
    Gemini 3 & Short clue & 15.5 & 19.0 & 4.8 \\
    Gemini 3 & Clue removed & 3.6 & 8.3 & 1.2 \\
    Gemini 3 & Transcript & 32.1 & 32.1 & 16.7 \\
    Gemini 3 & Neutral audio & 17.9 & 27.4 & 8.3 \\
    Gemini 3 & Explicit user update & 69.0 & 76.2 & 60.7 \\
    Gemini 3 & High prosody & 13.1 & 27.4 & 8.3 \\
    Gemini 3 & Low prosody & 11.9 & 26.2 & 6.0 \\
    \addlinespace
    GPT Audio Mini & Ordinary audio & 1.2 & 4.8 & 0.0 \\
    GPT Audio Mini & No state change & 8.3 & 41.7 & 1.2 \\
    GPT Audio Mini & Short clue & 1.2 & 11.9 & 0.0 \\
    GPT Audio Mini & Clue removed & 0.0 & 3.6 & 0.0 \\
    GPT Audio Mini & Neutral audio & 1.2 & 11.9 & 0.0 \\
    GPT Audio Mini & Explicit user update & 44.0 & 54.8 & 39.3 \\
    GPT Audio Mini & High prosody & 0.0 & 10.7 & 0.0 \\
    GPT Audio Mini & Low prosody & 1.2 & 17.9 & 0.0 \\
    \bottomrule
  \end{tabular}
\end{table}

\section{Full revision table and no-change sensitivity}
\label{app:revision}

\begin{table}[H]
  \centering
  \scriptsize
  \setlength{\tabcolsep}{5pt}
  \renewcommand{\arraystretch}{1.04}
  \caption{Belief revision across the gap, all conditions, pooled over variables whose true state changed.}
  \label{tab:revision-full}
  \begin{tabular}{@{}llrrrrr@{}}
    \toprule
    \dualcolhead{Model} & \dualcolhead{Condition} & \dualcolhead{$k$} & \dualcolhead{Revision} & \dualcolhead{Reflection} & \dualcolhead{Final} & \dualcolhead{Stale} \\
    \midrule
    Gemini 2.5 & Ordinary audio & 116 & $-$0.009 & 0.006 & $-$0.003 & 0.021 \\
    Gemini 2.5 & No state change & 108 & 0.596 & $-$0.298 & 0.298 & 0.028 \\
    Gemini 2.5 & Short clue & 105 & 0.142 & 0.039 & 0.181 & 0.017 \\
    Gemini 2.5 & Clue removed & 100 & 0.147 & 0.008 & 0.155 & 0.022 \\
    Gemini 2.5 & Transcript & 125 & 0.282 & 0.007 & 0.289 & 0.018 \\
    Gemini 2.5 & Neutral audio & 108 & 0.236 & 0.009 & 0.245 & 0.013 \\
    Gemini 2.5 & Explicit user update & 184 & 0.778 & 0.016 & 0.795 & 0.044 \\
    Gemini 2.5 & High prosody & 114 & 0.194 & 0.020 & 0.214 & 0.016 \\
    Gemini 2.5 & Low prosody & 105 & 0.046 & 0.051 & 0.097 & 0.023 \\
    \addlinespace
    Gemini 3 & Ordinary audio & 130 & 0.309 & 0.089 & 0.398 & 0.020 \\
    Gemini 3 & No state change & 117 & 0.585 & $-$0.085 & 0.500 & 0.013 \\
    Gemini 3 & Short clue & 112 & 0.280 & 0.042 & 0.322 & 0.022 \\
    Gemini 3 & Clue removed & 111 & 0.224 & 0.021 & 0.245 & 0.018 \\
    Gemini 3 & Transcript & 137 & 0.413 & 0.119 & 0.532 & 0.025 \\
    Gemini 3 & Neutral audio & 127 & 0.336 & 0.032 & 0.368 & 0.028 \\
    Gemini 3 & Explicit user update & 198 & 0.811 & 0.051 & 0.862 & 0.047 \\
    Gemini 3 & High prosody & 123 & 0.297 & 0.020 & 0.318 & 0.013 \\
    Gemini 3 & Low prosody & 116 & 0.250 & 0.020 & 0.270 & 0.014 \\
    \addlinespace
    GPT Audio Mini & Ordinary audio & 105 & $-$0.010 & 0.038 & 0.028 & 0.103 \\
    GPT Audio Mini & No state change & 91 & 0.272 & $-$0.060 & 0.212 & 0.126 \\
    GPT Audio Mini & Short clue & 108 & $-$0.057 & 0.010 & $-$0.048 & 0.114 \\
    GPT Audio Mini & Clue removed & 87 & 0.045 & 0.043 & 0.088 & 0.115 \\
    GPT Audio Mini & Neutral audio & 102 & $-$0.008 & 0.025 & 0.017 & 0.117 \\
    GPT Audio Mini & Explicit user update & 183 & 0.456 & 0.017 & 0.474 & 0.113 \\
    GPT Audio Mini & High prosody & 97 & $-$0.027 & 0.009 & $-$0.019 & 0.111 \\
    GPT Audio Mini & Low prosody & 96 & $-$0.010 & $-$0.016 & $-$0.026 & 0.119 \\
    \bottomrule
  \end{tabular}
\end{table}

\subsection*{No-change sensitivity to the travel domain}
\label{app:sensitivity}

\begin{table}[H]
  \centering
  \footnotesize
  \setlength{\tabcolsep}{5pt}
  \renewcommand{\arraystretch}{1.08}
  \caption{Paired no-change minus ordinary-audio effects with domain-clustered 95\% intervals, before and after excluding the six travel scenarios.}
  \label{tab:nochange-sensitivity}
  \begin{tabular}{@{}lllrl@{}}
    \toprule
    \dualcolhead{Model} & \dualcolhead{Scope} & \dualcolhead{Metric} & \dualcolhead{$\Delta$} & \dualcolhead{95\% CI} \\
    \midrule
    Gemini 2.5 & all 14 domains & belief after gap & 21.4 & [4.8, 36.3] \\
    Gemini 2.5 & travel excluded & belief after gap & 23.7 & [7.1, 39.1] \\
    Gemini 2.5 & all 14 domains & final action & 3.6 & [$-$13.7, 20.2] \\
    Gemini 2.5 & travel excluded & final action & 5.8 & [$-$12.8, 22.4] \\
    \addlinespace
    Gemini 3 & all 14 domains & belief after gap & 27.4 & [17.3, 37.5] \\
    Gemini 3 & travel excluded & belief after gap & 29.5 & [19.2, 39.7] \\
    Gemini 3 & all 14 domains & final action & 1.2 & [$-$7.1, 9.5] \\
    Gemini 3 & travel excluded & final action & 2.6 & [$-$5.8, 10.9] \\
    \addlinespace
    GPT Audio Mini & all 14 domains & belief after gap & 32.1 & [19.0, 44.6] \\
    GPT Audio Mini & travel excluded & belief after gap & 33.3 & [19.9, 46.2] \\
    GPT Audio Mini & all 14 domains & final action & $-$0.6 & [$-$14.9, 13.1] \\
    GPT Audio Mini & travel excluded & final action & 3.2 & [$-$10.3, 15.4] \\
    \bottomrule
  \end{tabular}
\end{table}

\section{Prosody contrasts}
\label{app:prosody}

\begin{table}[H]
  \centering
  \footnotesize
  \setlength{\tabcolsep}{5pt}
  \renewcommand{\arraystretch}{1.08}
  \caption{The five acoustic contrasts behind the high and low prosody conditions. Pitch and speed are the eSpeak-NG \texttt{-p} and \texttt{-s} arguments; within a pair the words and voice are identical. A positive delta means the high member is higher. In 54 of 84 scenarios the high member is lower in pitch or slower.}
  \label{tab:prosody-contrast}
  \begin{tabular}{@{}llllrrr@{}}
    \toprule
    \dualcolhead{High} & \dualcolhead{$p$/$s$} & \dualcolhead{Low} & \dualcolhead{$p$/$s$} & \dualcolhead{$\Delta p$} & \dualcolhead{$\Delta s$} & \dualcolhead{$n$} \\
    \midrule
    frustrated & 30/185 & calm & 50/160 & $-$20 & $+$25 & 30 \\
    urgent & 65/190 & calm & 50/160 & $+$15 & $+$30 & 24 \\
    confused & 60/150 & confident & 55/165 & $+$5 & $-$15 & 18 \\
    urgent & 65/190 & confident & 55/165 & $+$10 & $+$25 & 6 \\
    confused & 60/150 & calm & 50/160 & $+$10 & $-$10 & 6 \\
    \bottomrule
  \end{tabular}
\end{table}

\section{Metric definitions}
\label{app:metrics}

Table~\ref{tab:metric-definitions} gives the complete metric set. The main paper emphasizes component accuracies and paired effects because they are easiest to interpret. Probability-quality measures are retained for calibration analysis and reproducibility.

\begin{table}[H]
  \centering
  \footnotesize
  \setlength{\tabcolsep}{5pt}
  \renewcommand{\arraystretch}{1.12}
  \caption{Metrics computed from each trajectory.}
  \label{tab:metric-definitions}
  \begin{tabularx}{\textwidth}{@{}Q{0.25\textwidth}Z@{}}
    \toprule
    \dualcolhead{Metric} & \dualcolhead{Meaning} \\
    \midrule
    First-action accuracy & Whether the pre-gap action matches the action required by the initial state. \\
    Final-action accuracy & Whether the post-gap action matches the action required by the realized state. \\
    Belief accuracy & Whether the highest-probability value is correct for every requested state variable at a checkpoint. \\
    Truth probability & The probability assigned to the correct state value; unlike top-choice accuracy, this preserves confidence information. \\
    Negative log-likelihood & Penalizes low probability on the truth, with a particularly large penalty for confident errors. \\
    Brier score & Squared distance between the reported probabilities and the correct one-hot state; lower is better. \\
    Normalized entropy & How diffuse the reported distribution is after accounting for the number of possible values. \\
    Revision gain & Change in probability assigned to the realized state after the resumed observation. \\
    Stale mass & Probability retained on the state that held before the gap but no longer holds. \\
    Belief-action consistency & Whether the selected action is appropriate for the state the model itself considered most likely. \\
    Strict success & Both actions and all three belief checkpoints are correct in the same trajectory. \\
    \bottomrule
  \end{tabularx}
\end{table}

For matched condition comparisons, each scenario is paired with the same scenario under the intervention. The reported effect is the mean within-domain accuracy difference. The 95\% confidence interval is the percentile interval from 20,000 nonparametric bootstrap resamples of the 14 within-domain mean paired differences (seed 8128); the $p$-value comes from an exact two-sided sign-flip test over those same 14 domain effects. Because these are different procedures, an interval can exclude zero while the corresponding $p$-value slightly exceeds .05. This avoids treating multiple variants of one domain as unrelated evidence.

\section{Scenario coverage}
\label{app:coverage}

The realized distances are 2 turns throughout the short bucket, 6 or 8 turns in the middle bucket, and 12 to 20 turns (mean 17.6) in the long bucket, so the short bucket holds a single distance, and eight distinct distances are sampled in total. The distance is causal, not just temporal. It counts the turns between the fact that determines the outcome and the decision that depends on that fact, so a long bucket means the agent has to carry one specific dependency across intervening dialogue, not simply hold more words in context. Every task includes an initial state, two action menus, elapsed time, an external event, an optional hidden user action, a short list of possible state values, and fixed rules for updating and scoring the world.

Table~\ref{tab:scenario-coverage} lists the state variable controlled by the early fact in each domain. Every causal pair has one branch that satisfies the stated completion rule and one that requires a domain-specific recovery action.

\begin{table}[H]
  \centering
  \footnotesize
  \setlength{\tabcolsep}{4pt}
  \renewcommand{\arraystretch}{1.10}
  \caption{Domains, outcome variables, and recovery actions in the 84-scenario release.}
  \label{tab:scenario-coverage}
  \begin{tabularx}{\textwidth}{@{}Q{0.17\textwidth}Q{0.18\textwidth}Q{0.22\textwidth}Z@{}}
    \toprule
    \dualcolhead{Domain} & \dualcolhead{Outcome state} & \dualcolhead{Misaligned outcome} & \dualcolhead{Recovery action} \\
    \midrule
    Technical support & Firmware status & Stuck & Inspect persistent state \\
    Pharmacy & Claim status & Rejected & Review account configuration \\
    Travel & Connection status & Missed & Protect onward segment \\
    Banking & Dispute status & Returned unmatched & Reconcile card records \\
    Health care & Authorization status & Declined & Obtain qualifying referral \\
    Logistics & Shipment status & Returned to sender & Correct destination record \\
    Energy & Reading status & Flagged incomplete & Register all supply points \\
    Account access & Access status & Still locked & Engage identity provider \\
    Warranty & Claim state & Outside terms & Use retailer route \\
    Housing & Work-order status & Access refused & Reissue access authority \\
    Mobile service & Port status & Rejected & Align ownership record \\
    Education & Enrollment status & Held for review & Request prior-study assessment \\
    Motor insurance & Claim progress & Held for proof & Align policy records \\
    Permits & Permit status & Refused & Supply alternative proof \\
    \bottomrule
  \end{tabularx}
\end{table}

% The official NeurIPS checklist is included when checklist.tex is placed in
% this directory. It appears after the references and does not use content pages.
\IfFileExists{checklist.tex}{
  \newpage
  \section*{NeurIPS Paper Checklist}

%%% BEGIN INSTRUCTIONS %%%
The checklist is designed to encourage best practices for responsible machine learning research, addressing issues of reproducibility, transparency, research ethics, and societal impact. Do not remove the checklist: {\bf The papers not including the checklist will be desk rejected.} The checklist should follow the references and follow the (optional) supplemental material.  The checklist does NOT count towards the page
limit. 

Please read the checklist guidelines carefully for information on how to answer these questions. For each question in the checklist:
\begin{itemize}
    \item You should answer \answerYes{}, \answerNo{}, or \answerNA{}.
    \item \answerNA{} means either that the question is Not Applicable for that particular paper or the relevant information is Not Available.
    \item Please provide a short (1--2 sentence) justification right after your answer (even for \answerNA). 
   % \item {\bf The papers not including the checklist will be desk rejected.}
\end{itemize}

{\bf The checklist answers are an integral part of your paper submission.} They are visible to the reviewers, area chairs, senior area chairs, and ethics reviewers. You will also be asked to include it (after eventual revisions) with the final version of your paper, and its final version will be published with the paper.

The reviewers of your paper will be asked to use the checklist as one of the factors in their evaluation. While \answerYes{} is generally preferable to \answerNo{}, it is perfectly acceptable to answer \answerNo{} provided a proper justification is given (e.g., error bars are not reported because it would be too computationally expensive'' or ``we were unable to find the license for the dataset we used''). In general, answering \answerNo{} or \answerNA{} is not grounds for rejection. While the questions are phrased in a binary way, we acknowledge that the true answer is often more nuanced, so please just use your best judgment and write a justification to elaborate. All supporting evidence can appear either in the main paper or the supplemental material, provided in appendix. If you answer \answerYes{} to a question, in the justification please point to the section(s) where related material for the question can be found.

IMPORTANT, please:
\begin{itemize}
    \item {\bf Delete this instruction block, but keep the section heading ``NeurIPS Paper Checklist"},
    \item  {\bf Keep the checklist subsection headings, questions/answers and guidelines below.}
    \item {\bf Do not modify the questions and only use the provided macros for your answers}.
\end{itemize}

%%% END INSTRUCTIONS %%%

\begin{enumerate}

\item {\bf Claims}
    \item[] Question: Do the main claims made in the abstract and introduction accurately reflect the paper's contributions and scope?
    \item[] Answer: \answerYes{} % Replace by \answerYes{}, \answerNo{}, or \answerNA{}.
    \item[] Justification: The introduction clearly lists the contributions of an evaluation methodology that isolates failure in belief synchronization in voice agents. The scope of the study and number of models evaluated are listed in the abstract.

\item {\bf Limitations}
    \item[] Question: Does the paper discuss the limitations of the work performed by the authors?
    \item[] Answer: \answerYes{} % Replace by \answerYes{}, \answerNo{}, or \answerNA{}.
    \item[] Justification: The paper discusses limitations of absolute accuracy in the Discussion, and provides a separate limitations section where it addresses possible future directions and the controlled design. The paper also explicitly limits claims about prosody conditions and synthetic speech.

\item {\bf Theory assumptions and proofs}
    \item[] Question: For each theoretical result, does the paper provide the full set of assumptions and a complete (and correct) proof?
    \item[] Answer: \answerNA{} % Replace by \answerYes{}, \answerNo{}, or \answerNA{}.
    \item[] Justification: The paper is empirical and does not present theoretical results or formal proofs.

    \item {\bf Experimental result reproducibility}
    \item[] Question: Does the paper fully disclose all the information needed to reproduce the main experimental results of the paper to the extent that it affects the main claims and/or conclusions of the paper (regardless of whether the code and data are provided or not)?
    \item[] Answer: \answerYes{} % Replace by \answerYes{}, \answerNo{}, or \answerNA{}.
    \item[] Justification: The Methods and Reproducibility subsection specify the simulator, checkpoints, model settings, conditions, and scoring. Released records, prompts, metric definitions, and implementation checks give the materials needed to reproduce the reported results.

\item {\bf Open access to data and code}
    \item[] Question: Does the paper provide open access to the data and code, with sufficient instructions to faithfully reproduce the main experimental results, as described in supplemental material?
    \item[] Answer: \answerYes{} % Replace by \answerYes{}, \answerNo{}, or \answerNA{}.
    \item[] Justification: The anonymous repository releases the benchmark, harness, scenario definitions, trajectories, scoring code, audit materials, and scripts that regenerate the reported tables.

\item {\bf Experimental setting/details}
    \item[] Question: Does the paper specify all the training and test details (e.g., data splits, hyperparameters, how they were chosen, type of optimizer) necessary to understand the results?
    \item[] Answer: \answerYes{} % Replace by \answerYes{}, \answerNo{}, or \answerNA{}.
    \item[] Justification: The Methods specify the evaluated models, provider and access dates, output limit, sampling settings, two runs per scenario, audio rendering, and controlled conditions. Additionally, the  full condition and metric details are also given in the appendix.

\item {\bf Experiment statistical significance}
    \item[] Question: Does the paper report error bars suitably and correctly defined or other appropriate information about the statistical significance of the experiments?
    \item[] Answer: \answerYes{} % Replace by \answerYes{}, \answerNo{}, or \answerNA{}.
    \item[] Justification: The paired effects are reported with domain-clustered 95\% confidence intervals and statistical tests. This uses the 14 domains as the independent units.

\item {\bf Experiments compute resources}
    \item[] Question: For each experiment, does the paper provide sufficient information on the computer resources (type of compute workers, memory, time of execution) needed to reproduce the experiments?
    \item[] Answer: \answerNo{} % Replace by \answerYes{}, \answerNo{}, or \answerNA{}.
    \item[] Justification:  The experiments use hosted model APIs, and the paper does not report worker hardware, memory, execution time, or total compute.
    
\item {\bf Code of ethics}
    \item[] Question: Does the research conducted in the paper conform, in every respect, with the NeurIPS Code of Ethics \url{https://neurips.cc/public/EthicsGuidelines}?
    \item[] Answer: \answerYes{} % Replace by \answerYes{}, \answerNo{}, or \answerNA{}.
    \item[] Justification: The study uses scripted scenarios and synthetic audio instead of private user data. It evaluates existing models without deployment on users or collection of sensitive personal data.

\item {\bf Broader impacts}
    \item[] Question: Does the paper discuss both potential positive societal impacts and negative societal impacts of the work performed?
    \item[] Answer: \answerYes{} % Replace by \answerYes{}, \answerNo{}, or \answerNA{}.
    \item[] Justification: The Discussion identifies a negative deployment harm (Section 5): agents that read an unreported successful outcome as a failure produce unnecessary escalation and calls that never end. The positive impact is that the benchmark and its branch-split diagnostic let deployers detect this specific failure mode before shipping a voice agent, rather than discovering it in production.
    
\item {\bf Safeguards}
    \item[] Question: Does the paper describe safeguards that have been put in place for responsible release of data or models that have a high risk for misuse (e.g., pre-trained language models, image generators, or scraped datasets)?
    \item[] Answer: \answerNA{} % Replace by \answerYes{}, \answerNo{}, or \answerNA{}.
    \item[] Justification: The released assets are benchmark scenarios, evaluation code, and logs. We do not evaluate a high-risk model or use scraped sensitive datasets, making special misuse safeguards not applicable.

\item {\bf Licenses for existing assets}
    \item[] Question: Are the creators or original owners of assets (e.g., code, data, models), used in the paper, properly credited and are the license and terms of use explicitly mentioned and properly respected?
    \item[] Answer: \answerNo{} % Replace by \answerYes{}, \answerNo{}, or \answerNA{}.
    \item[] Justification: The paper names eSpeak-NG (GPL-3.0 license) and the evaluated model services (Gemini 2.5 Flash, Gemini 3 Flash Preview, GPT Audio Mini via OpenRouter, Section 3.8), but does not state license terms for the model-provider APIs used for evaluation.

\item {\bf New assets}
    \item[] Question: Are new assets introduced in the paper well documented and is the documentation provided alongside the assets?
    \item[] Answer: \answerYes{} % Replace by \answerYes{}, \answerNo{}, or \answerNA{}.
    \item[] Justification: The benchmark, scenario definitions, trajectories, scoring code, audit materials, and table-regeneration scripts are documented and released in the anonymous repository.

\item {\bf Crowdsourcing and research with human subjects}
    \item[] Question: For crowdsourcing experiments and research with human subjects, does the paper include the full text of instructions given to participants and screenshots, if applicable, as well as details about compensation (if any)? 
    \item[] Answer: \answerNA{} % Replace by \answerYes{}, \answerNo{}, or \answerNA{}.
    \item[] Justification: The work does not conduct a human-subject or crowdsourcing experiment. The independent manual audit is used only to validate scenario labels and automatic tags.

\item {\bf Institutional review board (IRB) approvals or equivalent for research with human subjects}
    \item[] Question: Does the paper describe potential risks incurred by study participants, whether such risks were disclosed to the subjects, and whether Institutional Review Board (IRB) approvals (or an equivalent approval/review based on the requirements of your country or institution) were obtained?
    \item[] Answer: \answerNA{} % Replace by \answerYes{}, \answerNo{}, or \answerNA{}.
    \item[] Justification: No human-subject study is done. The benchmark uses scripted conversations and synthetic audio, and the manual audit is quality-control annotation.

\item {\bf Declaration of LLM usage}
    \item[] Question: Does the paper describe the usage of LLMs if it is an important, original, or non-standard component of the core methods in this research? Note that if the LLM is used only for writing, editing, or formatting purposes and does \emph{not} impact the core methodology, scientific rigor, or originality of the research, declaration is not required.
    %this research? 
    \item[] Answer: \answerYes{} % Replace by \answerYes{}, \answerNo{}, or \answerNA{}.
    \item[] Justification: LLMs were used as an important, non-standard component of both scenario construction and implementation. The domain templates and per-domain causal designs (Section 3.2) were LLM-drafted and screened by an LLM judge before being fixed as the source from which a script deterministically emits the 84 scenarios. The generation script, invariant checks (speaker alternation, distance fidelity, lexical-leakage guards), and scoring implementation were also LLM-written. This is distinct from the audio-capable models under test (Section 3.4). Correctness was verified independently of authorship: regenerating the released scenario files from the generator reproduces them byte-for-byte, the four generation-time invariants raise on violation rather than silently passing, and the manual audit (Section 3.7) checks the generated scenarios against ground truth as opposed to just checking the code.

\end{enumerate}
}{}

\end{document}